\documentclass[11pt]{article}

\usepackage[preprint]{acl}
\usepackage{times}
\usepackage{latexsym}
\usepackage[T1]{fontenc}
\usepackage[utf8]{inputenc}
\usepackage{microtype}
\usepackage[table]{xcolor}
\usepackage{pifont}
\usepackage{amssymb}
\usepackage{amsmath}
\usepackage{tikz}
\IfFileExists{inconsolata.sty}{\usepackage{inconsolata}}{}
\usepackage{graphicx}
\usepackage{booktabs}
\usepackage{tabularx}
\usepackage{array}
\newcolumntype{Y}{>{\raggedright\arraybackslash}X}

\title{Code World Models:\\Architectures, Capabilities, and Evaluation}
\author{
  \textbf{Yuqi Li}$^{1}$ \quad
  \textbf{Zike Wu}$^{2}$ \quad
  \textbf{Junming Liu}$^{3}$  \quad
  \textbf{Huiran Duan}$^{1}$\\
  \textbf{Jizhong Xiao}$^{1}$ \quad
  \textbf{Renjie Liao}$^{2}$ \quad
  \textbf{Yingli Tian}$^{1}$ \quad
  \textbf{Hao Wu}$^{4}$\thanks{Corresponding author.} \\
  $^{1}$The City College of New York, The City University of New York, USA \\
  $^{2}$The University of British Columbia, Canada \\
  $^{3}$The University of Melbourne, Australia \\
  $^{4}$Carnegie Mellon University, USA \\
  \texttt{hw5@andrew.cmu.edu}
}

\begin{document}
\maketitle
\begin{abstract}
Code world models couple executable representations with generative video: programs determine selected world transitions, while learned generators depict their consequences. Their central design choice is which responsibilities to assign to code. This review organizes that choice into six roles: rules and discrete state, physical and kinematic simulation, scene and layout proxies, verification and gating, persistence and memory, and world authoring. We compare how existing systems implement these roles and distinguish them from interface design and operating horizon. Relative to learned-transition world models, explicit execution supports inspectable rules, targeted interventions, and persistent state, but introduces authoring costs, modeling assumptions, and an execution--rendering fidelity gap. We further examine when tasks benefit from physical simulation, when lightweight rules or geometry suffice, and when direct generation can preserve useful visual freedom. Task-dependent evidence from Coda-DaVinci and an illustrative PairedStateBench case study ground this analysis without implying a universal ranking. Finally, we organize benchmarks by the responsibilities they test and connect failure attribution to program correctness, interface sufficiency, observation fidelity, and sustained interaction.
\end{abstract}

\section{Introduction}
\label{sec:introduction}

World models predict environmental evolution and support decisions through learned representations and imagined trajectories~\citep{ha2018worldmodels,hafner2025dreamerv3}. Generative video extends these capabilities to visually rich, action-conditioned environments~\citep{bruce2024genie,alonso2024diamond}. For interactive systems, the question is increasingly not only how realistic a prediction looks, but which component decides what is allowed to happen.

Consider a door that opens only after a player obtains a key. The system must retain possession off-screen, apply the precondition on return, and depict the resulting change. A learned generator may produce a plausible opening without satisfying the rule. Conversely, an executable engine may update the door correctly while its renderer leaves it visually closed. Code world models (CWMs) expose this division: programs or engines determine selected world transitions, and learned video generators realize the corresponding observations~\citep{chen2026cwm,huang2026pwm,ki2026stateworld,wu2026boxworld}.

The presence of code alone is not the defining property; all implemented world models use software. The distinction is whether an explicit runtime has authority over task-relevant state or trajectories, rather than asking a learned predictor to determine them from context. That authority can be narrow: a few inventory or status variables may suffice without a physical simulator. It can also be extensive, fixing geometry, contact dynamics, and camera trajectories. Understanding this boundary explains what executable control buys, what it costs, and why current systems adopt different interfaces.

More control is not uniformly preferable. A physically grounded proxy can enforce a required collision, yet an inadequately articulated human proxy can constrain otherwise natural motion. Coda-DaVinci makes this tension explicit through task-dependent comparisons and a workflow that selects between proxy-assisted and direct generation~\citep{ji2026codadavinci}. This motivates a second question: which responsibilities should a particular task assign to code, and when is physical simulation worth introducing?

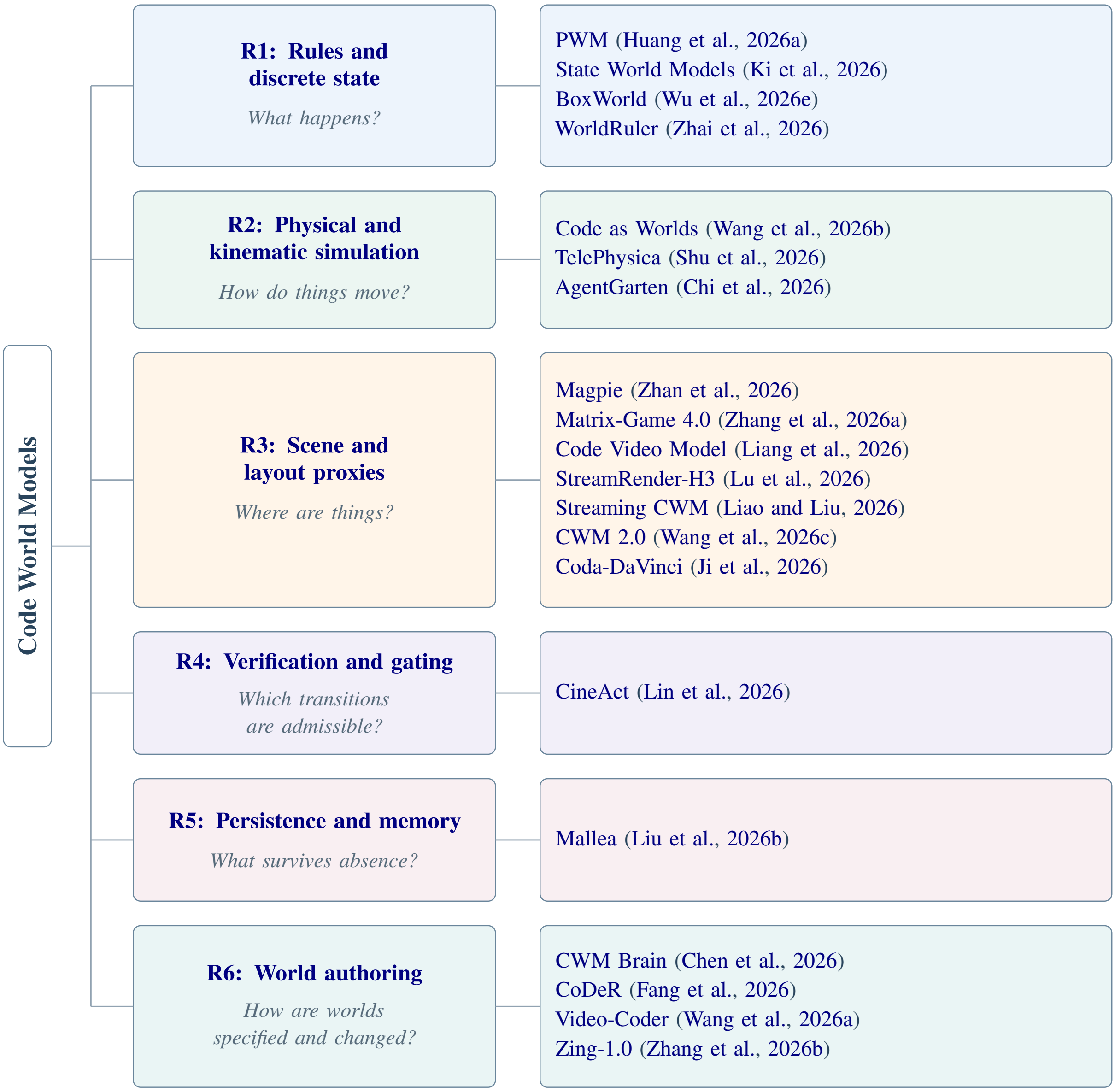
\begin{figure*}[t]
\centering
\begingroup%
\definecolor{taxInk}{HTML}{29445C}%
\definecolor{taxMuted}{HTML}{566A7A}%
\definecolor{taxOutline}{HTML}{69859B}%
\definecolor{taxEdge}{HTML}{91A2B1}%
\definecolor{taxRone}{HTML}{EDF4FC}%
\definecolor{taxRtwo}{HTML}{ECF6F2}%
\definecolor{taxRthree}{HTML}{FFF5E9}%
\definecolor{taxRfour}{HTML}{F2EFF9}%
\definecolor{taxRfive}{HTML}{F9EFF2}%
\definecolor{taxRsix}{HTML}{EAF5F5}%
\newcommand{\taxwork}[2]{\hyperlink{cite.#2}{#1}~\citep{#2}}%
\begin{tikzpicture}[x=\textwidth,y=-1pt,
  every node/.style={font=\fontsize{9}{12}\selectfont,inner sep=0pt,outer sep=0pt,text=taxInk},
  taxbox/.style={draw=taxOutline,line width=.45pt,rounded corners=3pt},
  taxedge/.style={draw=taxEdge,line width=.55pt},
  taxrole/.style={align=center,text width=.300\textwidth,font=\fontsize{9.3}{11}\selectfont},
  taxmethods/.style={anchor=west,align=left,text width=.485\textwidth}]
\path[use as bounding box] (0,0) rectangle (1,446);
\node[taxbox,fill=white,rotate=90,minimum width=164pt,
  minimum height=.043\textwidth,font=\fontsize{10.5}{12}\selectfont\bfseries,
  inner sep=4pt] (taxroot) at (.025,223) {Code World Models};
\draw[taxedge] (taxroot.south) -- (.082,223);
\draw[taxedge] (.082,35) -- (.082,411);
\draw[taxbox,fill=taxRone] (.120,2) rectangle (.445,68);
\node[taxrole] at (.2825,35) {\hyperref[subsec:role_r1]{\textbf{R1: Rules and\\discrete state}}\\[5pt]
  {\color{taxMuted}\fontsize{8.5}{10}\selectfont\itshape What happens?}};
\draw[taxbox,fill=taxRone] (.485,2) rectangle (.998,68);
\node[taxmethods] at (.499,35) {\taxwork{PWM}{huang2026pwm}\\
  \taxwork{State World Models}{ki2026stateworld}\\
  \taxwork{BoxWorld}{wu2026boxworld}\\
  \taxwork{WorldRuler}{zhai2026worldruler}};
\draw[taxedge] (.082,35) -- (.120,35);
\draw[taxedge] (.445,35) -- (.485,35);
\draw[taxbox,fill=taxRtwo] (.120,78) rectangle (.445,134);
\node[taxrole] at (.2825,106) {\hyperref[subsec:role_r2]{\textbf{R2: Physical and\\kinematic simulation}}\\[5pt]
  {\color{taxMuted}\fontsize{8.5}{10}\selectfont\itshape How do things move?}};
\draw[taxbox,fill=taxRtwo] (.485,78) rectangle (.998,134);
\node[taxmethods] at (.499,106) {\taxwork{Code as Worlds}{wang2026codeasworlds}\\
  \taxwork{TelePhysica}{shu2026telephysica}\\
  \taxwork{AgentGarten}{chi2026agentgarten}};
\draw[taxedge] (.082,106) -- (.120,106);
\draw[taxedge] (.445,106) -- (.485,106);
\draw[taxbox,fill=taxRthree] (.120,144) rectangle (.445,248);
\node[taxrole] at (.2825,196) {\hyperref[subsec:role_r3]{\textbf{R3: Scene and\\layout proxies}}\\[5pt]
  {\color{taxMuted}\fontsize{8.5}{10}\selectfont\itshape Where are things?}};
\draw[taxbox,fill=taxRthree] (.485,144) rectangle (.998,248);
\node[taxmethods] at (.499,196) {\taxwork{Magpie}{zhan2026magpie}\\
  \taxwork{Matrix-Game 4.0}{zhang2026matrixgame}\\
  \taxwork{Code Video Model}{liang2026codevideo}\\
  \taxwork{StreamRender-H3}{nvidia2026streamrender}\\
  \taxwork{Streaming CWM}{liao2026streaming}\\
  \taxwork{CWM 2.0}{wang2026cwm2}\\
  \taxwork{Coda-DaVinci}{ji2026codadavinci}};
\draw[taxedge] (.082,196) -- (.120,196);
\draw[taxedge] (.445,196) -- (.485,196);
\draw[taxbox,fill=taxRfour] (.120,258) rectangle (.445,308);
\node[taxrole] at (.2825,283) {\hyperref[subsec:role_r4]{\textbf{R4: Verification and gating}}\\[5pt]
  {\color{taxMuted}\fontsize{8.5}{10}\selectfont\itshape Which transitions\\are admissible?}};
\draw[taxbox,fill=taxRfour] (.485,258) rectangle (.998,308);
\node[taxmethods] at (.499,283) {\taxwork{CineAct}{lin2026cineact}};
\draw[taxedge] (.082,283) -- (.120,283);
\draw[taxedge] (.445,283) -- (.485,283);
\draw[taxbox,fill=taxRfive] (.120,318) rectangle (.445,368);
\node[taxrole] at (.2825,343) {\hyperref[subsec:role_r5]{\textbf{R5: Persistence and memory}}\\[5pt]
  {\color{taxMuted}\fontsize{8.5}{10}\selectfont\itshape What survives absence?}};
\draw[taxbox,fill=taxRfive] (.485,318) rectangle (.998,368);
\node[taxmethods] at (.499,343) {\taxwork{Mallea}{liu2026mallea}};
\draw[taxedge] (.082,343) -- (.120,343);
\draw[taxedge] (.445,343) -- (.485,343);
\draw[taxbox,fill=taxRsix] (.120,378) rectangle (.445,444);
\node[taxrole] at (.2825,411) {\hyperref[subsec:role_r6]{\textbf{R6: World authoring}}\\[5pt]
  {\color{taxMuted}\fontsize{8.5}{10}\selectfont\itshape How are worlds\\specified and changed?}};
\draw[taxbox,fill=taxRsix] (.485,378) rectangle (.998,444);
\node[taxmethods] at (.499,411) {\taxwork{CWM Brain}{chen2026cwm}\\
  \taxwork{CoDeR}{fang2026coder}\\
  \taxwork{Video-Coder}{wang2026videocoder}\\
  \taxwork{Zing-1.0}{zhang2026zing}};
\draw[taxedge] (.082,411) -- (.120,411);
\draw[taxedge] (.445,411) -- (.485,411);
\end{tikzpicture}%
\endgroup%
\caption{Taxonomy of the twenty surveyed systems by the six code responsibilities developed in Section~\ref{subsec:code_roles}. Questions describe each responsibility, and primary group assignments match Table~\ref{tab:methods}. Roles are non-exclusive; additional responsibilities are recorded in the table. Role headings and method citations are clickable.}
\label{fig:taxonomy}
\end{figure*}

We provide a dedicated synthesis of code-driven visual world models around these questions. First, we classify six responsibilities of code and compare their concrete implementations, separating code roles from interface format and operating horizon. Second, we analyze the benefits and costs of moving authority across the execution--generation boundary and develop task-dependent guidance for rules, geometry, physical simulation, and direct generation. Third, we organize evaluation by the responsibility being tested, using reported task-adaptation evidence and PairedStateBench results as complementary case studies. Figure~\ref{fig:taxonomy} organizes the twenty surveyed systems by these six roles; Table~\ref{tab:methods} compares their implementations and records additional responsibilities within the same grouping. Sections~\ref{sec:background}--\ref{sec:methods} establish the scope and mechanisms; Sections~\ref{sec:task_adaptive}--\ref{sec:benchmarks} connect task selection to evaluation; Section~\ref{sec:future} develops the remaining research questions.

\section{Foundations and Scope}
\label{sec:background}
\label{sec:scope}

\subsection{Learned transitions and executable authority}
\label{subsec:background_worldmodels}

Early neural world models learned compressed dynamics for control, and DreamerV3 uses imagined trajectories across diverse tasks~\citep{ha2018worldmodels,hafner2025dreamerv3}. Video-based approaches broaden the observation space: Sora explores visual simulation, Genie learns action-controllable environments, DIAMOND learns policies in a diffusion world model, and GameNGen predicts game frames from observations and actions~\citep{brooks2024simulators,bruce2024genie,alonso2024diamond,valevski2025gamengen}. LingBot-World provides an open interactive video simulator~\citep{robbyant2026lingbotworld}. We call this comparison class \emph{learned-transition world models}; ``traditional world model'' would be ambiguous because explicit simulators also have a long history.

The distinction concerns responsibility, not the absence of structure or memory in learned models. A learned-transition model can use object representations, action constraints, and retrieval. In a CWM, however, an external executable representation settles designated transitions before their visual realization. The runtime itself may contain learned components, and its program may be generated by a learned coding agent. PhysGen already illustrates the decomposition in a bounded setting through rigid-body simulation followed by generative refinement~\citep{liu2024physgen}.

Related learned dynamics illustrate why physical structure alone does not establish executable authority. PastNet introduces Fourier-domain physical inductive biases into video prediction~\citep{wu2024pastnet}, while multimodal neuroevolution searches physical forecasting architectures using prediction error and computational cost~\citep{li2026evolving}. Spatiotemporal Forecasting as Planning uses a generative world model and reward-guided search to improve forecasts~\citep{wu2025sfp}. These approaches provide context for structured prediction and planning; their learned transitions do not by themselves satisfy the executable-runtime criterion used here.

\begin{table*}[t]
\centering
\small
\setlength{\tabcolsep}{5pt}
\renewcommand{\arraystretch}{1.10}
\begin{tabularx}{\textwidth}{
  >{\raggedright\arraybackslash\bfseries}p{.17\textwidth}
  >{\raggedright\arraybackslash}p{.355\textwidth}
  Y}
\toprule
\rowcolor[HTML]{EBEFF2}
\rule{0pt}{2.4ex}Dimension & \textbf{Learned-transition world models} & \textbf{Code-driven visual world models} \\
\midrule
State transitions
  & A predictor uses observations, latent state, actions, and context to infer transitions.
  & The runtime determines selected transitions or trajectories. The renderer fills in visual detail. \\
\addlinespace[3pt]
Rule changes
  & Changing a rule relies on conditioning, adaptation, or learned generalization.
  & Users edit rules or parameters and replay the program to check the rendered outcome. \\
\addlinespace[3pt]
Persistence
  & Tests establish what recurrent state, context, or memory retains.
  & Named variables and checkpoints preserve specified state. Visual continuity is tracked separately. \\
\addlinespace[3pt]
Inspection
  & Researchers can probe predicted states, outputs, and learned representations.
  & Users can inspect rules, event traces, invariants, and interventions. Programs still need validation. \\
\addlinespace[3pt]
Generalization
  & Learned priors support varied appearances and motions but can fail on unfamiliar rules.
  & Programs can compose known rules. Visual fidelity and physical validity require separate tests. \\
\addlinespace[3pt]
Cost drivers
  & Major costs include training data, learning dynamics, context length, and inference.
  & Beyond rendering, costs include authoring, parameterization, simulation, interface design, and reconciling state with video. \\
\bottomrule
\end{tabularx}
\caption{\textbf{Who determines the next state?} The comparison concerns selected transitions. Both model families can use code and learning, and neither guarantees deterministic or correct video.}
\label{tab:world_model_comparison}
\end{table*}

Table~\ref{tab:world_model_comparison} identifies the resulting trade-offs. Executing an edited rule can preserve its exact semantics for a fixed program and inputs, without guaranteeing correct video or fidelity to real-world physics. Counterfactual control requires changing a designated variable while holding the remaining specification fixed; it does not follow merely from sampling another video. Likewise, code can execute a new rule composition without retraining the runtime, but a renderer may still fail to express the unfamiliar consequence. Physical generalization remains a separate empirical question~\citep{kang2025physicallaws}.

\subsection{Architectural scope and operating horizon}
\label{subsec:inclusion}

We require three properties jointly: an external executable representation maintains world-relevant state; its execution determines trajectories, interactions, or transitions; and a learned video generator produces observations conditioned on that execution. A script that only invokes a video API is insufficient. Designer-authored engines can qualify without LLM-written code, and discrete rule engines can qualify without numerical physics. Pure latent or pixel prediction, static scene generation, and simulation without generative video fall outside this scope. The term also differs from Meta's \emph{Code World Model}, a code language model concerned with program execution rather than the executable-world--video architecture studied here~\citep{metafair2025cwm}.

We distinguish \emph{bounded rollouts} from \emph{persistent operation}. The former construct and render finite trajectories, as in Code Video Model and Video-Coder~\citep{liang2026codevideo,wang2026videocoder}. The latter retain executable state for continued actions or restoration. Persistence does not establish low latency, reliable closed-loop control, or correct off-screen appearance. A checkpointable simulator can support persistent state even when its published video comparisons remain bounded. For Code as Worlds, we include the executable-rollout-to-video component; its physical question-answering evaluation is outside the direct benchmark corpus~\citep{wang2026codeasworlds}. Coda-DaVinci's proxy route qualifies, while its direct-generation route is a comparison and routing option rather than a standalone CWM~\citep{ji2026codadavinci}.

\paragraph{Literature identification and evidence.}
The base literature snapshot covers reports and project releases available through 25 November 2026; this revision additionally inspects Coda-DaVinci v2 and the supporting sources cited here. Searches combine code world model, programmable world model, code-driven video generation, and stateful world rendering, followed by primary reports, author-linked projects, and cited antecedents. Versioned reports distinguish evolving evidence. The scope is a representative architectural synthesis, not a claim to exhaustive retrieval of every release after that snapshot. Evaluation comparisons retain their source protocols and reported measurement units.

\subsection{Relationship to existing surveys}
\label{subsec:related_surveys}

Existing surveys organize world models through representations and prediction~\citep{ding2025worldsurvey}, video simulation and applications~\citep{zhu2025sorasurvey}, interactive control and memory~\citep{liu2026interactiveworldsurvey}, or benchmark protocols and metrics~\citep{zhang2026worldbenchmarks}. Recent work also organizes interactive worlds around the action--state--observation loop~\citep{li2026pixelstostates}. The broader agent-harness survey explicitly covers executable state, generative rendering, and separate program and visual checks~\citep{fan2026agentharness}; these architectural ideas are shared context, not exclusive claims of this review. Table~\ref{tab:survey_comparison} describes these emphases in words. Our contribution is the allocation of responsibility between executable state evolution and learned visual generation: what code decides, how systems expose those decisions, when execution is useful, and which measurements can localize failures. This focus complements broader reviews rather than treating their different scopes as missing capabilities.

\begin{table*}[t]
\centering
\small
\setlength{\tabcolsep}{4pt}
\renewcommand{\arraystretch}{1.10}
\begin{tabularx}{\textwidth}{@{}
  >{\raggedright\arraybackslash}p{.22\textwidth}
  YY@{}}
\toprule
\textbf{Review and cited version} & \textbf{Organizing focus} & \textbf{Relationship to the present scope} \\
\midrule
\citet{ding2025worldsurvey}\newline ACM CSUR, 2025
  & World-model representations, prediction, and applications
  & Broad conceptual background; includes simulation-guided generation among its methods \\
\addlinespace[3pt]
\citet{zhu2025sorasurvey}\newline arXiv v2, 2025
  & General world models across video generation, driving, and autonomous agents
  & Connects model families, applications, and evaluation beyond executable-world rendering \\
\addlinespace[3pt]
\citet{liu2026interactiveworldsurvey}\newline arXiv, 2026
  & Action control, memory, responsiveness, and interactive-video evaluation
  & Covers interactive-system requirements, including related simulator-conditioned generation \\
\addlinespace[3pt]
\citet{zhang2026worldbenchmarks}\newline Preprint v2, 2026
  & Benchmark targets, protocols, metrics, and data
  & Distinguishes perceptual and functional outcomes across a broader world-model benchmark corpus \\
\addlinespace[3pt]
\citet{li2026pixelstostates}\newline arXiv v1, 2026
  & Interactive worlds through an action--state--observation loop
  & Relates game-engine state, memory, and consequences; motivates separating world state from observations \\
\addlinespace[3pt]
\citet{fan2026agentharness}\newline arXiv v1, 2026
  & Agent harnesses for video generation, world modeling, and self-improvement
  & Explicitly covers executable state and rendering, program checks, and visual fidelity; these principles overlap with our scope \\
\midrule
This review
  & Code responsibilities and the boundary between executable decisions and generated observations
  & Relates rules, simulation, proxies, gating, persistence, and authoring to failure attribution and stage-specific evaluation \\
\bottomrule
\end{tabularx}
\caption{Complementary review scopes, described by organizing emphasis rather than binary coverage scores. The comparison refers to the cited manuscript versions; it does not imply that other reviews omit every topic outside their main focus.}
\label{tab:survey_comparison}
\end{table*}

\section{Roles of Code and Their Implementations}
\label{sec:methods}
\label{sec:architecture}

\subsection{The execution--generation boundary}
\label{subsec:architecture}

\begin{figure*}[t]
\centering
\includegraphics[width=\textwidth]{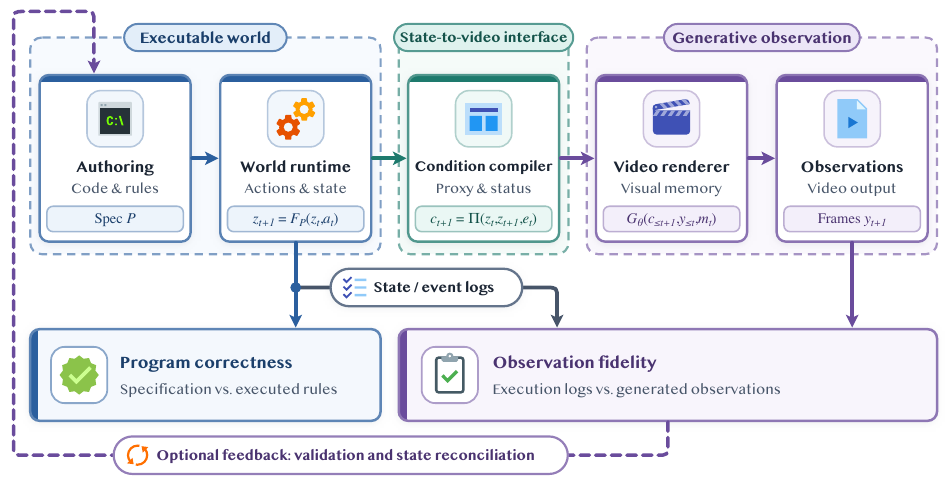}
\caption{Execution--generation decomposition. Program correctness checks execution against the intended specification; observation fidelity checks generated frames against execution records. Dashed feedback denotes an optional validated update. The runtime can use rules, kinematics, or physical simulation.}
\label{fig:architecture}
\end{figure*}

The common architecture contains authoring, an executable runtime, a condition compiler, and a generative renderer (Figure~\ref{fig:architecture}). A useful abstraction is
\begin{equation}
\begin{aligned}
z_{t+1} &= F_{P}(z_t,a_t),\\
c_{t+1} &= \Pi(z_t,z_{t+1},e_t),\\
y_{t+1} &\sim G_{\theta}(c_{\leq t+1},y_{\leq t},m_t),
\end{aligned}
\label{eq:boundary}
\end{equation}
where $P$ is a program or engine specification, $z_t$ its explicit state, $a_t$ an action, $e_t$ an execution record, $c_t$ a visual or symbolic condition, $y_t$ generated observations, and $m_t$ appearance memory. $F_P$ can apply discrete rules, authored kinematics, or numerical physics; a physical solver is not mandatory. The notation abstracts both frame streams and bounded clips.

Only selected variables need executable authority. Inventory, object existence, health, and event progress can determine later behavior, while texture may remain generative. The assignment is task-dependent: smoke may be an appearance effect or a quantity whose transport determines the outcome. More variables in $z_t$ create more inspectable constraints, but also require reliable definitions, initialization, and reconciliation. Exact execution of a misspecified $P$ is still a world-modeling error.

\subsection{Six responsibilities of code}
\label{subsec:code_roles}
\label{subsec:construction}

The six roles in Figure~\ref{fig:taxonomy} describe decisions made by code. We use the same role labels and primary system groups throughout this section and Table~\ref{tab:methods}. A primary group identifies the emphasis of our discussion, while the table records additional roles supported by each system. Interface representation and operating horizon are separate implementation dimensions, discussed in Section~\ref{subsec:interfaces}; dedicated benchmarks are organized by their evaluation targets in Section~\ref{sec:benchmarks}.

\paragraph{R1: Rules and discrete state---what happens.}
\label{subsec:role_r1}
BoxWorld generates a rule-bearing engine from user instructions and a template; the engine resolves interactions and exports object boxes, persistent attributes, and changing statuses~\citep{wu2026boxworld}. State World Models similarly settles actions under explicit rules, then communicates consequences through event instructions and an editable 3D preview~\citep{ki2026stateworld}. WorldRuler instead represents triggers, preconditions, and effects in an executable rule graph, linking rule targets to visible entities through dynamic binding~\citep{zhai2026worldruler}. Programmable World Model (PWM) maintains global state and projects augmented boxes into identity, semantic, and direction maps~\citep{huang2026pwm}. These mechanisms separate deciding a consequence from drawing it. Their advantage is targeted rule editing and intervention; their dependency is a correct state schema and a renderer that understands each update. Executable rules support compositional control without proving compositional visual generalization.

\paragraph{R2: Physical and kinematic simulation---how things move.}
\label{subsec:role_r2}
PhysGen uses rigid-body simulation to guide generative refinement~\citep{liu2024physgen}. Code as Worlds constructs and refines candidate simulation programs from textual or visual evidence before re-rendering their rollouts with Wan2.2-VACE and an internal video model~\citep{wang2026codeasworlds}. TelePhysica couples scene reconstruction with silhouette and gravitational-equilibrium checks, then advances rigid, articulated, cloth, and deformable objects in a checkpointable solver~\citep{shu2026telephysica}. AgentGarten exposes simulation backends to a shared learned renderer and studies agents in the resulting worlds~\citep{chi2026agentgarten}. A solver makes modeled forces and contacts inspectable; authored keyframes can instead fix a desired trajectory without explaining its cause. Both differ from a generator inventing motion, and neither removes errors in inferred geometry, material parameters, or numerical approximation.

\paragraph{R3: Scene and layout proxies---where things are.}
\label{subsec:role_r3}
CWM and Code Video Model compile executable scenes into coarse visual previews; the latter restricts conditioning to early denoising steps to preserve structure while reducing flat proxy appearance~\citep{chen2026cwm,liang2026codevideo}. Magpie, whose report lists Mogo AI as its affiliation, serves rendering separately from an engine producing white-box frames~\citep{zhan2026magpie}. Matrix-Game 4.0 combines low-poly previews with dynamic captions and appearance references; StreamRender-H3 uses semantic frame maps; and Invoker-Render in CWM 2.0 accommodates structural proxies at different granularities~\citep{zhang2026matrixgame,nvidia2026streamrender,wang2026cwm2}. Coda-DaVinci varies proxy construction with task requirements~\citep{ji2026codadavinci}. Geometry can anchor cameras, visibility, and relative placement even when physical forces are irrelevant. Its cost is the effort to construct useful proxies and the possibility that inaccurate geometry or articulation constrains the generated video.

\paragraph{R4: Verification and gating---which transitions are admissible.}
\label{subsec:role_r4}
CineAct checks action preconditions and goal reachability in a symbolic scene graph before constructing a verified target image for first--last-frame generation~\citep{lin2026cineact}. TelePhysica's reconstruction checks gate a different stage: whether the proposed physical scene is acceptable before rollout. WorldRuler's rule predicates govern event activation; its joint checkpoints enable restoration of rule execution~\citep{shu2026telephysica,zhai2026worldruler}. Gating can reject an illegal move before rendering, but a reachable endpoint does not certify the intervening motion, and a checkpoint is not itself a correctness proof. Validation has to match the responsibility being checked: state invariants, geometric feasibility, physical plausibility, and visual compliance are distinct tests.

\paragraph{R5: Persistence and memory---what survives absence.}
\label{subsec:role_r5}
PWM preserves off-screen entities while using temporal and geometry-aligned spatial memory for appearance. WorldRuler checkpoints rules, object states, execution progress, and bindings. CoDeR registers generated appearance back onto surfaces, while Mallea organizes behavior and appearance around objects~\citep{huang2026pwm,zhai2026worldruler,fang2026coder,liu2026mallea}. These are different kinds of memory. An inventory variable can persist while a character's texture drifts; an appearance cache can reproduce a room while forgetting that an absent object was destroyed. Persistent operation therefore requires both authoritative state continuity and compatible visual reconstruction. Mallea's report offers primarily qualitative evidence, with quantitative memory ablations still unavailable in the reviewed version.

Learned-world-model memory offers a complementary comparison. FutureWorlds maintains bounded histories separately for candidate futures, whereas ReCAP preserves an initial scene anchor and recent visual--action blocks while discarding older generated history~\citep{wu2026futureworlds,wu2026recap}. Both motivate separating persistent scene information from recent rollout context. In a CWM, however, visual-context selection must also remain consistent with the runtime's authoritative state.

\paragraph{R6: World authoring---how worlds are specified and changed.}
\label{subsec:role_r6}
CWM assigns executable world construction to a coding agent; CoDeR coordinates five authoring roles and composes Three.js modules through Logical Spaces and explicit interfaces~\citep{chen2026cwm,fang2026coder}. Video-Coder trains construction policies through supervised trajectories and reinforcement learning using execution and video rewards~\citep{wang2026videocoder}. Zing-1.0 provides WorldKit-based authoring coupled to an online engine, while BoxWorld generates lightweight rule engines from user specifications~\citep{zhang2026zing,wu2026boxworld}. These approaches replace part of manual authoring with generation, testing, and repair. They differ in whether improvement comes from runtime orchestration, reusable modules, or learned coding policies. Successful code execution is a necessary build check, not evidence that the program implements every requested behavior.

\begin{table*}[p]
  \centering
  \footnotesize
  \setlength{\tabcolsep}{3.5pt}
  \renewcommand{\arraystretch}{1.06}
  \begin{tabularx}{\textwidth}{@{}
    >{\raggedright\arraybackslash}p{.21\textwidth}
    >{\raggedright\arraybackslash}p{.10\textwidth}
    >{\centering\arraybackslash}p{.055\textwidth}
    YY@{}}
    \toprule
    \textbf{System} & \textbf{Roles} & \textbf{Mode} & \textbf{Execution--generation boundary} & \textbf{Reported evidence / scope} \\
    \midrule
    \multicolumn{5}{@{}l}{\textit{R1: Rules and discrete state}} \\
    PWM \citep{huang2026pwm}
      & R1, R3, R5, R6 & P
      & Global state; box-derived maps; LingBot with ControlNet
      & CombatStateBench; off-screen state demonstrations \\
    State World Models \citep{ki2026stateworld}
      & R1, R3, R4, R5 & P
      & Rule settlement; event text and 3D previews; frozen H3
      & Turn-based rule compliance; visual feedback \\
    BoxWorld \citep{wu2026boxworld}
      & R1, R3, R5, R6 & P
      & Agent-authored engines; boxes/status; causal LongLive
      & PairedStateBench; buffered streaming; multiple engines \\
    WorldRuler \citep{zhai2026worldruler}
      & R1, R4, R5 & P
      & Rule graph and object binding; local attribute replacement
      & RuleVerse; WorldState-Bench; save/load continuation \\
    \midrule
    \multicolumn{5}{@{}l}{\textit{R2: Physical and kinematic simulation}} \\
    Code as Worlds \citep{wang2026codeasworlds}
      & R2, R3, R4, R6 & B
      & Refined simulations; rollout video; Wan VACE / internal model
      & Finite rollout-to-video component only \\
    TelePhysica \citep{shu2026telephysica}
      & R2, R3, R4, R5, R6 & P
      & Checkpointable solver; trajectory renders; Wan VACE / H3
      & Reconstruction and bounded video tests are separate \\
    AgentGarten \citep{chi2026agentgarten}
      & R2, R3, R6 & B/P
      & Simulation backends; depth or normals; shared renderer
      & Interaction and agent-learning tasks; backend-dependent mode \\
    \midrule
    \multicolumn{5}{@{}l}{\textit{R3: Scene and layout proxies}} \\
    Magpie \citep{zhan2026magpie}
      & R1, R3 & P
      & Game engine; white-box frames; separate render server
      & Interactive game system \\
    Matrix-Game 4.0 \citep{zhang2026matrixgame}
      & R1, R3, R6 & P
      & Low-poly frames and captions; Wan2.2-Fun control
      & Playable-system throughput and response latency \\
    Code Video Model \citep{liang2026codevideo}
      & R3, R6 & B
      & Scene programs; previews and reference; early-step H3 control
      & CodeVideoBench; bounded generation \\
    StreamRender-H3 \citep{nvidia2026streamrender}
      & R1, R3 & P
      & Racing engine; semantic maps; two-step streaming H3
      & Project demonstration; engine settles transitions \\
    Streaming CWM \citep{liao2026streaming}
      & R3 & P
      & Inherited executable proxy pipeline; four-step causal H3
      & Streaming extension; reported setting is not real time \\
    CWM 2.0 \citep{wang2026cwm2}
      & R3 & P
      & Engine proxies at multiple detail levels; four-step causal H3
      & Rendering comparison; long racing demonstration \\
    Coda-DaVinci \citep{ji2026codadavinci}
      & R2, R3, R6 & B
      & Direct/proxy routing; entity detail; optional physics
      & Bounded generation; proxy branch supplies executable world trajectories \\
    \midrule
    \multicolumn{5}{@{}l}{\textit{R4: Verification and gating}} \\
    CineAct \citep{lin2026cineact}
      & R1, R4, R5 & P
      & Symbolic preconditions and goals; verified endpoint images
      & Branch admissibility; motion between endpoints not certified \\
    \midrule
    \multicolumn{5}{@{}l}{\textit{R5: Persistence and memory}} \\
    Mallea \citep{liu2026mallea}
      & R1, R3, R5, R6 & P
      & Object rules; geometry and appearance memory
      & Qualitative evidence; quantitative ablations pending \\
    \midrule
    \multicolumn{5}{@{}l}{\textit{R6: World authoring}} \\
    CWM Brain \citep{chen2026cwm}
      & R1, R3, R5, R6 & P
      & Coding agent; executable state and coarse proxies; H3 LoRA
      & Qualitative prototype; authoring reliability unresolved \\
    CoDeR \citep{fang2026coder}
      & R3, R5, R6 & P
      & Modular programs; whitebox/depth; appearance registration
      & Perceptual and user evaluation; long-rollout failures \\
    Video-Coder \citep{wang2026videocoder}
      & R3, R6 & B
      & Learned coding policy; dynamic programs and draft renders
      & Execution/video rewards; bounded generation \\
    Zing-1.0 \citep{zhang2026zing}
      & R1, R3, R6 & P
      & WorldKit authoring/runtime; proxies and references; causal H3
      & Playable system; multi-GPU serving throughput \\
    \bottomrule
  \end{tabularx}
  \caption{Systems grouped by the same six primary code responsibilities as Figure~\ref{fig:taxonomy} and Section~\ref{subsec:code_roles}, with selected additional roles recorded explicitly. Placement identifies an analytical emphasis rather than exclusive membership. The independent mode axis distinguishes bounded rollouts (B) from persistent world state or runtimes (P); B/P depends on the backend. P does not establish real-time rendering, a validated closed loop, or sustained visual fidelity; for coupled renderers it describes the upstream executable system. H3 denotes MiniMax-H3.}
  \label{tab:methods}
\end{table*}

\subsection{Interfaces, horizons, and implementation costs}
\label{subsec:interfaces}
\label{subsec:comparisons}

Code roles and interface types are separate axes. Compact semantic states, dense proxy streams, and verified endpoints expose different information. BoxWorld's boxes and statuses can encode a decisive state change without fixing fine motion; a dense preview can specify geometry at every frame while omitting an inventory rule; CineAct can verify a destination while leaving most of the path to generation. They cannot be placed on one universal scale from weak to strong control. Semantic coverage, spatial detail, and temporal coverage must be distinguished.

The compiler $\Pi$ is consequently a potential bottleneck. If task-relevant distinctions disappear from the supplied conditions and history, the renderer cannot reliably recover which visible consequence is intended. Adding geometry may reduce this ambiguity but also transmit proxy defects. BoxWorld illustrates a different trade-off: its interface is recoverable from video with off-the-shelf perception, enabling training without engines or action-paired logs. Compatible 2D and 3D engines can export the same representation to one renderer~\citep{wu2026boxworld}. This is an existing form of interface portability; transfer to held-out rule compositions remains a separate question.

\paragraph{Operating horizon and interactive scheduling.}
\label{subsec:interactive}
Bounded authoring methods can validate a complete rollout before synthesis. Persistent systems must handle state updates, stale visual history, and possibly feedback during continued execution. BoxWorld asynchronously reads an engine-state buffer with a causal four-step renderer, reporting 20.7 FPS at $832\times480$~\citep{wu2026boxworld}. Streaming CWM causalizes the proxy pipeline, but its documented single-H200 setup takes 5.1 seconds for a 0.71-second chunk~\citep{liao2026streaming}. Matrix-Game 4.0 reports 60 FPS and 112 ms action-to-display latency at 480p on one RTX 5090; Zing-1.0 reports 23.82 FPS at $832\times480$ using one H200 and two H100 GPUs~\citep{zhang2026matrixgame,zhang2026zing}. CWM 2.0's four-step Progressive Forcing renderer and long demonstrations address continued synthesis, while the upstream engine retains rule execution~\citep{wang2026cwm2}. These examples separate state persistence, causal generation, throughput, and responsiveness. None substitutes for the others.

The costs follow the same boundaries: authoring and parameter identification before execution, computation during simulation, lost or excessive constraints at the interface, and renderer mismatch or feedback errors afterward. This decomposition suggests selecting the minimum executable commitment that preserves the task's required consequences, rather than maximizing simulation detail for every request.

Efficiency also depends on how learned components are trained. Frequency-aligned knowledge distillation transfers multi-scale spectral representations to lightweight forecasting students~\citep{li2025sdkd}. TAM instead supplies task-aware historical teacher references during distillation, with its memory and auxiliary components removed at student inference~\citep{li2026tam}. These are relevant precedents for reducing learned-model cost, although their forecasting results do not establish preservation of a CWM renderer's event timing or rule compliance; those properties require separate evaluation after compression.

\section{When Should a Task Use Execution or Simulation?}
\label{sec:task_adaptive}

\subsection{Task-dependent evidence}

Coda-DaVinci provides evidence against treating proxy detail or physical simulation as uniformly beneficial~\citep{ji2026codadavinci}. Its reported study scores consistency (C), instruction following (I), physical plausibility (P), and naturalness/realism (N) on a 0--3 scale across 94 cases: 33 scene-revisit, 29 complex-motion, and 32 physical-process tasks. Table~\ref{tab:coda_tradeoffs} shows how the same proxy configuration changes the trade-off across these task sets. On VGIF-Bench, its instruction score improves by 1.103 while physical plausibility and naturalness decrease by 0.173 and 0.552. A higher aggregate score would conceal these opposing effects.

\begin{table}[t]
\centering
\small
\setlength{\tabcolsep}{3pt}
\renewcommand{\arraystretch}{1.08}
\begin{tabularx}{\columnwidth}{Yrrrr}
\toprule
Task set & $\Delta$C & $\Delta$I & $\Delta$P & $\Delta$N \\
\midrule
WorldMemBench & +0.636 & +1.728 & +0.242 & +0.182 \\
VGIF-Bench & +0.483 & +1.103 & $-$0.173 & $-$0.552 \\
Principia & +0.438 & +0.594 & +0.500 & +0.438 \\
\bottomrule
\end{tabularx}
\caption{Task-dependent differences reported by Coda-DaVinci~\citep{ji2026codadavinci}: G1/P1/PE2 minus direct generation (0--3 score scale; source Table~1 and Appendix~C). G1 is medium granularity, P1 requires physics, and PE2 combines proxy-aware prompting with subject--color binding. These describe one configuration's successful-case scores, not the full adaptive framework or a universal gain from simulation.}
\label{tab:coda_tradeoffs}
\end{table}

The granularity study finds that coarse proxies preserve more naturalness on the complex-motion subset, while medium granularity can improve consistency. These whole-proxy comparisons motivate, but are distinct from, the framework's entity-dependent policy. Its physics comparison is specifically \emph{required simulation} (P1) versus \emph{optional simulation} (P0), not an isolated solver-on/off ablation. Positive pooled differences therefore do not justify a universal simulation policy. The comparisons describe successful cases, with unequal coverage in one configuration and incompletely matched raters, batches, and retry budgets~\citep{ji2026codadavinci}.

Coda-DaVinci implements task routing through prompt-guided agent assessment. Its routing instructions favor direct generation when natural movement dominates, proxy stiffness is a concern, and explicit control is unnecessary. Tasks requiring explicit control favor proxy construction, with coarse human and more structured object representations and physics for interactions the proxy can meaningfully represent. This is an implemented workflow policy, rather than a demonstrated optimal or calibrated selector. Its direct route also uses planning and review, so it should not be equated with the study's raw direct-generation baseline~\citep{ji2026codadavinci}.

\subsection{Separate three decisions}

The preceding evidence and the responsibilities in Section~\ref{sec:methods} motivate three distinct choices. The following guidance is our synthesis, not a newly evaluated routing algorithm.

\paragraph{First, decide which variables need executable authority.}
Exact inventory, event order, object identity, counters, or conditional outcomes favor an explicit state representation. They often need only a small rule engine. If a task asks for a visually plausible short event without persistent or counterfactual constraints, direct generation may suffice. Avoiding a physical solver does not require abandoning all executable control: camera paths, root trajectories, or a verified endpoint can still be fixed when those are the task's requirements.

\paragraph{Second, decide whether a physical solver addresses the failure.}
Use simulation when the outcome depends on represented mechanisms such as contact, support, momentum, or deformation, and when the geometry and parameters can be specified and checked at the required fidelity. A solver is less useful for a purely logical key--door rule, and its extra detail may be unnecessary for a camera revisit. If the dominant error is object-state grounding in the renderer, adding accurate forces to the engine does not directly fix it. Likewise, precise numerical integration of incorrect material properties does not establish a correct physical prediction.

\paragraph{Third, choose the least restrictive sufficient interface.}
Preserve the variables and temporal constraints needed by the task, while allowing the generator to complete unresolved visual detail. A mixed scene can simulate a rigid object, keep a human's global path and contact events explicit, and leave fine articulation to generation. Such delegation is appropriate only if the unspecified articulation is not itself the measured quantity. Detailed hand motion may be dispensable for an illustrative clip but essential for a grasping task. Dense control should therefore follow the task's error tolerance and the proxy's reliability, not object category alone.

\begin{table*}[t]
\centering
\small
\setlength{\tabcolsep}{5pt}
\renewcommand{\arraystretch}{1.12}
\begin{tabularx}{\textwidth}{p{.21\textwidth}YY}
\toprule
Task requirement & Suitable executable commitment & When to avoid or reduce physical simulation \\
\midrule
Conditional outcomes, inventory, off-screen events & Rule engine with explicit state, identities, and event records (R1/R5); expose relevant consequences to the renderer. & When forces and continuous mechanics do not determine the required outcome. \\
Camera revisits, layout, prescribed paths & Scene graph, geometric proxies, or authored kinematics (R3); preserve visibility and coordinates. & When geometry and timing suffice; a force solver adds little to the checked requirement. \\
Contact, support, or deformation determines success & Validated physical model and task-relevant parameters (R2), followed by checks that video follows the simulated consequence. & When the mechanism or parameters are unsupported, or the measured failure lies in rendering rather than execution. \\
Natural motion without exact state constraints & Direct generation, or coarse trajectory control if position and timing matter; delegate unconstrained detail. & When an inadequate articulated proxy reduces motion quality without enforcing a required constraint. \\
Mixed rules, objects, and human motion & Per-variable or per-entity allocation: explicit rules and critical object dynamics, coarser proxies for unresolved motion. & Avoid simulating detail that is irrelevant to the task; retain it when contact or articulation is part of the success criterion. \\
Unknown or poorly identified dynamics & Identify and test the model before treating its output as a physical prediction; use generated motion as a proposal where appropriate. & Do not mistake executable precision for validated dynamics; increase commitment only when evidence supports the model. \\
\bottomrule
\end{tabularx}
\caption{Task-dependent design guidance synthesized from code responsibilities and the reviewed evidence. These are conditional choices to evaluate, not experimentally established universal routing rules. Physical simulation, lightweight execution, and direct generation are distinct alternatives.}
\label{tab:task_routing}
\end{table*}

Table~\ref{tab:task_routing} makes these choices concrete. This allocation is not a monotonic progression from direct generation to full simulation. Symbolic control may be strong on rules but weak on trajectories; a detailed simulator may reproduce motion while missing a fictional condition. The useful boundary is the one that assigns each required consequence to a component capable of representing and validating it.

\subsection{Evaluate the choice, not only the selected output}

A task-adaptive system should be compared with always-direct, always-proxy, lightweight-rule, and physics-assisted alternatives under matched task information and total budgets. Include build failures and repairs, and report results by rule dependence, geometric precision, physical mechanism, and motion complexity. A routing decision is useful when it improves task-level success at an acceptable cost, not merely when its accepted videos look better. For mixed policies, hold the execution trace fixed while varying interface density, and hold the interface fixed while varying renderer adaptation where feasible. Compare persistent-state tasks through continuation and revisitation; bounded video preference alone cannot establish that the selected route preserves future behavior. Measuring selection errors and the gap to the best tested route would expose when automatic delegation helps and when it chooses the wrong tool.

\section{Benchmarks and Evaluation}
\label{sec:benchmarks}

\subsection{Evaluation targets and evidence}
\label{subsec:dedicated_benchmarks}

Code roles imply different tests: rule execution requires contrasting outcomes, state maintenance requires correct entities and statuses, and rendering requires agreement with an execution trace. Table~\ref{tab:benchmarks} groups six direct benchmark resources by their primary target. Their scales retain the original units; branch pairs, camera views, and proxy variants are not interchangeable with independent episodes.

\begin{table*}[t]
  \centering
  \small
  \setlength{\tabcolsep}{3.5pt}
  \renewcommand{\arraystretch}{1.08}
  \begin{tabularx}{\textwidth}{@{}
    >{\raggedright\arraybackslash}p{.21\textwidth}
    >{\raggedright\arraybackslash}p{.13\textwidth}
    YYY@{}}
    \toprule
    \textbf{Benchmark} & \textbf{Scale} & \textbf{Supplied control / intervention} & \textbf{Metrics} & \textbf{What the evidence tests} \\
    \midrule
    \multicolumn{5}{@{}l}{\textit{Rule-dependent outcomes: R1, with persistence assessed where the protocol supports it}} \\
    WorldState-Bench \citep{ki2026stateworld}
      & 50 twin pairs
      & Same initial appearance and action; hidden state changes
      & EndFollow; PairFollow; PairStrict; TwinContrast
      & Both rule-dependent endings; supplied-rule compliance \\
    \addlinespace[3pt]
    PairedStateBench \citep{wu2026boxworld}
      & 87 cases; 37 pairs
      & Shared initial scene/layout; contrasting actions
      & Trigger; Suppress; Paired-CF; State-Fid; OnTime; Task
      & Required and forbidden consequences; paired and full-task behavior \\
    \addlinespace[3pt]
    RuleVerse \citep{zhai2026worldruler}
      & 3,200 pairs; 300 test
      & Rule-enabled/disabled branches; saved rule and execution state
      & RSR; FCR; post-load consistency
      & Rule realization and continuation after restoration; training/test split \\
    \midrule
    \multicolumn{5}{@{}l}{\textit{Executable-trace rendering: the projection of R1--R3 into observations}} \\
    PROWBench \citep{huang2026prowbench}
      & 170 episodes; 600 proxies
      & Recorded states, timestamped events, and camera views
      & LRA; ISR; localization; persistence
      & Video agreement with a supplied execution trace \\
    \midrule
    \multicolumn{5}{@{}l}{\textit{Entity and status realization: visible evidence of R1 state}} \\
    CombatStateBench \citep{huang2026pwm}
      & 50 clips
      & Prescribed visible-alive counts and death states
      & CountAcc; StateAcc
      & Visible count/status; StateAcc does not check identity or certify off-screen persistence \\
    \midrule
    \multicolumn{5}{@{}l}{\textit{Bounded conditioned generation: R3 interfaces and their rendered outputs}} \\
    CodeVideoBench \citep{liang2026codevideo,codevideoteam2026bench}
      & 22 cases; 8 applications
      & Executable previews and appearance assets
      & Structure; Style; Quality
      & Bounded video generation; not sustained rule execution \\
    \bottomrule
  \end{tabularx}
  \caption{Benchmarks classified by the stage or code responsibility that their protocols expose. The same architecture can require evidence from several groups. Sizes retain their original units; clips, pairs, episodes, and proxy views are not interchangeable. These measurements do not by themselves validate autonomous program construction (R6) or all transition guards (R4).}
  \label{tab:benchmarks}
\end{table*}

\paragraph{Rule-dependent outcomes.}
WorldState-Bench provides 50 twin pairs with the same initial frame and action but different hidden states and required endings. Its harness supplies rules and settles actions, so paired success establishes rule-grounded compliance rather than autonomous rule discovery~\citep{ki2026stateworld}. PairedStateBench instead varies actions across branches sharing an initial scene; Section~\ref{subsec:pairedstate_results} examines this distinction quantitatively. RuleVerse contains 3,200 rule-enabled/disabled pairs from Habitat and GTA-V, split into 2,900 training and 300 test pairs. Rule Success Rate checks identity, trigger, effect, timing, and persistence. Full Completion Rate averages stage, ordering, and final-goal scores rather than requiring joint success. Save/load tests additionally probe continuation of rule-dependent behavior~\citep{zhai2026worldruler}.

\paragraph{Executable-trace rendering.}
PROWBench supplies state and event records for 170 episodes and 600 proxy videos, including synchronized views for part of the corpus. Logic-Render Alignment and Interaction Success Rate assess agreement with those records~\citep{huang2026prowbench}. Given execution traces make rendering errors observable, but do not establish that a generated program implements the intended specification.

\paragraph{Entity and status realization.}
CombatStateBench uses 50 clips, 400 count frames, and 50 death events checked in three frames each. Qwen3.6-27B judges RGB without privileged annotations. Count Accuracy requires the exact visible-alive count; State Accuracy accepts any dead character without matching identity or location. The reported 94\% and 98\% concern these criteria, not full event correctness or off-screen persistence~\citep{huang2026pwm}.

\paragraph{Bounded conditioned generation.}
CodeVideoBench supplies executable previews and assets for 22 cases across eight applications, evaluating structure, style, and quality~\citep{liang2026codevideo,codevideoteam2026bench}. It probes how a generator realizes a program-conditioned clip, without requiring sustained online state evolution.

\subsection{PairedStateBench: an illustrative case study}
\label{subsec:pairedstate_results}

Tables~\ref{tab:authored_state} and~\ref{tab:pairedstate_difficulty} summarize PairedStateBench results from the BoxWorld evaluation~\citep{wu2026boxworld}, including extended baseline comparisons. We analyze these results as one example of rule-dependent rendering. PairedStateBench comprises 87 cases across 16 families and 37 branch pairs; Easy, Medium, and Hard contain 23, 28, and 36 cases. Paired branches share the initial scene and layout but receive different actions. Baselines include LingBot variants, HY-World 1.5~\citep{hunyuan2025hyworld15}, YUME 1.5~\citep{mao2026yume15}, and LongLive~\citep{yang2026longlive}.

\begin{table*}[t]
    \centering
    \footnotesize
    \setlength{\tabcolsep}{3pt}
    \renewcommand{\arraystretch}{1.05}
    \caption{\textbf{Overall results on PairedStateBench.} All scores are percentages except FPS. $^\dagger$Evaluated camera-control variant of LingBot-v2. Oracle variants additionally receive interaction consequences as text. LongLive (Event-aligned) receives engine-state descriptions as prompt updates at the triggered times.}
    \label{tab:authored_state}
    \begin{tabular*}{\textwidth}{@{\extracolsep{\fill}}lrrrrrrr@{}}
        \toprule
        Method & FPS$^{\uparrow}$ & Trigger$^{\uparrow}$ & Suppress$^{\uparrow}$ & Paired-CF$^{\uparrow}$ & State-Fid$^{\uparrow}$ & OnTime$^{\uparrow}$ & Task$^{\uparrow}$ \\
        \midrule
        LingBot-v1 & 0.05 & 53.5 & 11.1 & 16.2 & 43.1 & 44.5 & 25.3 \\
        LingBot-v1 (Oracle) & 0.05 & 45.5 & 25.4 & 16.2 & 42.3 & 27.7 & 18.4 \\
        LingBot-v2$^\dagger$ & 13.3 & 21.3 & 63.5 & 10.8 & 46.1 & 14.3 & 11.5 \\
        LingBot-v2$^\dagger$ (Oracle) & 13.3 & 19.0 & 69.8 & 16.2 & 57.1 & 17.5 & 11.5 \\
        HY-World 1.5 & 3.1 & 3.3 & 63.5 & 8.1 & 42.1 & 2.3 & 8.0 \\
        HY-World 1.5 (Oracle) & 3.1 & 4.0 & 63.5 & 10.8 & 41.9 & 2.3 & 10.3 \\
        YUME 1.5 & 8.3 & 28.8 & 14.3 & 13.5 & 30.4 & 18.7 & 11.5 \\
        YUME 1.5 (Oracle) & 8.3 & 30.5 & 31.7 & 16.2 & 32.7 & 21.3 & 8.0 \\
        LongLive & 20.7 & 10.7 & 50.8 & 13.5 & 36.2 & 5.7 & 8.0 \\
        LongLive (Event-aligned) & 20.7 & 16.5 & 60.3 & 10.8 & 42.5 & 14.2 & 6.9 \\
        BoxWorld & 20.7 & 92.2 & 90.5 & 97.3 & 91.6 & 91.2 & 83.9 \\
        \bottomrule
    \end{tabular*}
\end{table*}

\begin{table*}[t]
    \centering
    \footnotesize
    \setlength{\tabcolsep}{3pt}
    \renewcommand{\arraystretch}{1.05}
    \caption{\textbf{PairedStateBench results by difficulty.} Scores and variant definitions follow Table~\ref{tab:authored_state}. ``--'' indicates that Suppress is not applicable to Easy cases, which do not specify forbidden consequences.}
    \label{tab:pairedstate_difficulty}
    \begin{tabular*}{\textwidth}{@{\extracolsep{\fill}}lrrrrrrr@{}}
        \toprule
        Method & FPS$^{\uparrow}$ & Trigger$^{\uparrow}$ & Suppress$^{\uparrow}$ & Paired-CF$^{\uparrow}$ & State-Fid$^{\uparrow}$ & OnTime$^{\uparrow}$ & Task$^{\uparrow}$ \\
        \midrule
        \rowcolor{black!6}
        \multicolumn{8}{l}{\textit{Easy}} \\
        LingBot-v1 & 0.05 & 75.0 & -- & 60.0 & 38.3 & 75.0 & 47.8 \\
        LingBot-v1 (Oracle) & 0.05 & 50.0 & -- & 30.0 & 5.3 & 50.0 & 26.1 \\
        LingBot-v2$^\dagger$ & 13.3 & 25.0 & -- & 20.0 & 6.9 & 25.0 & 30.4 \\
        LingBot-v2$^\dagger$ (Oracle) & 13.3 & 50.0 & -- & 40.0 & 50.0 & 50.0 & 39.1 \\
        HY-World 1.5 & 3.1 & 0.0 & -- & 30.0 & 3.2 & 0.0 & 17.4 \\
        HY-World 1.5 (Oracle) & 3.1 & 0.0 & -- & 40.0 & 2.1 & 0.0 & 21.7 \\
        YUME 1.5 & 8.3 & 50.0 & -- & 50.0 & 35.1 & 50.0 & 26.1 \\
        YUME 1.5 (Oracle) & 8.3 & 75.0 & -- & 50.0 & 43.6 & 75.0 & 26.1 \\
        LongLive & 20.7 & 0.0 & -- & 30.0 & 0.0 & 0.0 & 26.1 \\
        LongLive (Event-aligned) & 20.7 & 25.0 & -- & 20.0 & 54.8 & 25.0 & 13.0 \\
        BoxWorld & 20.7 & 100.0 & -- & 100.0 & 98.4 & 100.0 & 82.6 \\
        \midrule
        \rowcolor{black!6}
        \multicolumn{8}{l}{\textit{Medium}} \\
        LingBot-v1 & 0.05 & 55.4 & 20.0 & 0.0 & 51.9 & 43.1 & 32.1 \\
        LingBot-v1 (Oracle) & 0.05 & 50.4 & 20.0 & 0.0 & 53.4 & 25.4 & 25.0 \\
        LingBot-v2$^\dagger$ & 13.3 & 26.1 & 100.0 & 0.0 & 53.6 & 10.9 & 7.1 \\
        LingBot-v2$^\dagger$ (Oracle) & 13.3 & 15.2 & 100.0 & 0.0 & 59.9 & 12.0 & 3.6 \\
        HY-World 1.5 & 3.1 & 4.3 & 80.0 & 0.0 & 52.3 & 2.2 & 7.1 \\
        HY-World 1.5 (Oracle) & 3.1 & 4.3 & 60.0 & 0.0 & 50.3 & 2.2 & 7.1 \\
        YUME 1.5 & 8.3 & 33.7 & 40.0 & 0.0 & 37.3 & 19.6 & 10.7 \\
        YUME 1.5 (Oracle) & 8.3 & 31.5 & 80.0 & 0.0 & 39.6 & 15.2 & 3.6 \\
        LongLive & 20.7 & 13.0 & 100.0 & 0.0 & 52.6 & 6.5 & 3.6 \\
        LongLive (Event-aligned) & 20.7 & 10.9 & 100.0 & 0.0 & 57.7 & 8.7 & 7.1 \\
        BoxWorld & 20.7 & 85.9 & 100.0 & 100.0 & 90.2 & 85.9 & 89.3 \\
        \midrule
        \rowcolor{black!6}
        \multicolumn{8}{l}{\textit{Hard}} \\
        LingBot-v1 & 0.05 & 47.8 & 8.3 & 0.0 & 36.7 & 40.6 & 5.6 \\
        LingBot-v1 (Oracle) & 0.05 & 39.9 & 27.1 & 15.8 & 37.7 & 26.1 & 8.3 \\
        LingBot-v2$^\dagger$ & 13.3 & 15.9 & 52.1 & 10.5 & 44.6 & 15.9 & 2.8 \\
        LingBot-v2$^\dagger$ (Oracle) & 13.3 & 17.4 & 60.4 & 10.5 & 55.7 & 17.4 & 0.0 \\
        HY-World 1.5 & 3.1 & 2.9 & 58.3 & 0.0 & 38.5 & 2.9 & 2.8 \\
        HY-World 1.5 (Oracle) & 3.1 & 4.3 & 64.6 & 0.0 & 39.7 & 2.9 & 5.6 \\
        YUME 1.5 & 8.3 & 20.3 & 6.3 & 0.0 & 24.5 & 12.3 & 2.8 \\
        YUME 1.5 (Oracle) & 8.3 & 21.7 & 16.7 & 5.3 & 26.2 & 18.1 & 0.0 \\
        LongLive & 20.7 & 10.1 & 35.4 & 10.5 & 27.5 & 5.8 & 0.0 \\
        LongLive (Event-aligned) & 20.7 & 20.7 & 47.9 & 10.5 & 29.4 & 17.8 & 2.8 \\
        BoxWorld & 20.7 & 97.1 & 87.5 & 94.7 & 91.9 & 94.9 & 80.6 \\
        \bottomrule
    \end{tabular*}
\end{table*}

\paragraph{What the scores establish.}
Trigger measures required events; Suppress measures avoidance of forbidden consequences and is inapplicable to Easy cases. Paired-CF requires both branch outcomes. State-Fid assesses stable state intervals, OnTime measures transition timing, and Task checks all stages, constraints, ordering, and final outcomes~\citep{wu2026boxworld}. BoxWorld reaches 97.3\% Paired-CF and 83.9\% Task overall, exceeding the strongest baseline for each by 81.1 and 58.6 percentage points. On Hard cases, its 94.7\% Paired-CF and 80.6\% Task compare with baseline maxima of 15.8\% and 8.3\%. Conversely, several baselines obtain 100.0\% Suppress but 0.0\% Paired-CF on Medium cases: avoiding forbidden changes alone does not establish correct interaction.

\paragraph{Information access and conditioning.}
The LongLive (Event-aligned) control uses the same backbone as BoxWorld and receives engine-state descriptions as prompt updates at the triggered times. Relative to LongLive, OnTime increases from 5.7\% to 14.2\%, but Paired-CF falls from 13.5\% to 10.8\% and Task from 8.0\% to 6.9\%. Thus, timed access to engine-state text alone does not reproduce BoxWorld's performance. The comparison supports object-level grounding together with its training adaptation; it does not isolate representation from training, since both differ from the text-conditioned backbone. The reported 20.7 FPS tie measures throughput, not equal action-response latency.

\paragraph{Controlled component evidence.}
Controlled ablations provide more targeted evidence~\citep{wu2026boxworld}. Replacing dynamic status with static descriptions reduces Trigger from 92.2\% to 42.5\% and OnTime from 91.2\% to 16.1\%, identifying the contribution of changing state to event realization and timing. With engine-exported sequences fixed, Stage 1, Stage 2, and Stage 3 yield Paired-CF of 64.9\%, 67.6\%, and 97.3\%, and Task of 49.4\%, 64.4\%, and 83.9\%. Stage 2 improves Suppress from 60.3\% to 85.7\% while Trigger decreases from 87.3\% to 82.0\%; Stage 3 improves all six metrics over Stage 2. These results distinguish learning selective transitions from merely triggering events, and show the additional contribution of rollout distillation.

Together, the controls connect interface semantics and renderer adaptation to observed behavior. They establish neither correctness of every authored engine nor universal superiority over learned dynamics. The main comparison and the ablations measure complementary aspects of the BoxWorld configuration.

\subsection{Failure attribution along the pipeline}
\label{subsec:evaluation_evidence}

Attribution should locate the first disagreement between a requested world and its generated observations. \emph{Construction and runtime} checks compare executable transitions with an independently specified rule, physical constraint, or goal. Generated-program and supplied-program tracks can separate authoring failures from downstream failures. TelePhysica, for example, evaluates reconstruction on 100 scenes but its principal video-synthesis comparison covers seven; these measure different stages~\citep{shu2026telephysica}. CineAct's action-admissibility checks similarly concern accepted transitions, not every intermediate video frame~\citep{lin2026cineact}.

The \emph{condition compiler} should then be checked for lost identities, omitted status changes, incorrect projections, and timing mismatches. With a correct trace and faithful conditions held fixed, remaining discrepancies can be attributed to \emph{rendering}: missed effects, unintended changes, or appearance drift. Finally, \emph{feedback} requires a separate test of whether a visual discrepancy corrupts subsequent state or is reconciled correctly. Adaptive execution choices discussed in Section~\ref{sec:task_adaptive} add another decision to evaluate: whether the chosen control route improves the task outcome at its incurred cost.

Complementary measurements should retain their scope. Code as Worlds evaluates trajectory fidelity; AgentGarten evaluates agent learning~\citep{wang2026codeasworlds,chi2026agentgarten}. CoDeR combines WorldScore and VBench with 30 valid user questionnaires~\citep{fang2026coder}. VBench and WorldScore measure visual quality and controllability~\citep{huang2024vbench,duan2025worldscore}; WorldModelBench and WorldSimBench add physical adherence and embodied evaluation~\citep{li2025worldmodelbench,qin2025worldsimbench}. Visual plausibility and adherence to an authored rule remain distinct, especially for fictional worlds.

GeoFlip adds a complementary test of physical sensitivity: paired initial scenes change geometry while keeping textual prompts and shared physical settings fixed, producing different reference outcomes~\citep{li2026geoflip}. Unlike action-branch tests, these interventions probe whether a generator responds to the geometry that determines an event. Its separate assessments of event correctness, structural integrity, and reference similarity can help distinguish plausible appearance from correct physical consequences.

\subsection{Reliable interaction and reporting}
\label{sec:evaluation_protocol}

An end-to-end protocol should retain specifications, program versions, seeds, actions, identities, and event timestamps. Report unsuccessful builds and runtime failures, and disclose dependencies shared by the executor and its verifier. Match conditioning access across controls and specify which variable each paired test changes. Inspect event participants, timing, forbidden consequences, and state after delayed triggers, off-screen events, and save/load continuation. Hold out rule--object combinations; rendering one execution in several styles does not establish new-rule generalization.

Publish judge versions, prompts, frame sampling, human audits, and metric aggregation. Estimate uncertainty over independent episodes while preserving branch pairs. Report authoring and repair effort alongside runtime hardware, memory, throughput, and action-to-displayed-consequence latency, including compilation, conditioning, decoding, and communication. These recommendations connect code responsibilities to measured reliability; differing tasks, information access, and aggregation units preclude a unified leaderboard across the surveyed benchmarks.

\section{Future Directions}
\label{sec:future}

\subsection{Verifiable authoring and persistent execution}

Role-based analysis shifts authoring evaluation from whether code runs to whether it implements the requested world. Typed state schemas, behavioral contracts, and held-out action sequences can test rule coverage before expensive video generation. Counterexamples can guide targeted repair while regression tests preserve established behaviors. For persistent worlds, adding a rule should preserve compatible state, pending events, and checkpoint semantics. A separate dynamics-discovery track should test whether inferred mechanisms survive interventions, rather than equating implementation of supplied rules with discovery of physical laws. Repair cost and requirement coverage should accompany appearance quality.

\subsection{Task-adaptive allocation and portable interfaces}

The next step beyond fixed proxy recipes is to predict which variables require explicit control and how much detail their interfaces need. Coda-DaVinci demonstrates task routing and entity-dependent proxy construction; open questions include uncertainty estimation, routing errors, cost-aware selection, and policies that change commitment during an interaction~\citep{ji2026codadavinci}. Switching from learned motion to a solver also requires consistent state initialization and a way to preserve unaffected variables.

Portable rendering already has concrete instances. BoxWorld trains a video-recoverable object interface and reuses it across compatible engines; AgentGarten connects multiple simulation backends to a shared renderer~\citep{wu2026boxworld,chi2026agentgarten}. Further progress should test unseen engines, object--rule compositions, and interface mismatches rather than present portability itself as entirely future work. A reusable representation should preserve relevant decisions while exposing enough uncertainty to avoid treating an incomplete proxy as a complete world.

\subsection{Execution--rendering contracts and closed-loop evaluation}

Contracts between runtime and renderer can identify required identities, states, events, and timing while leaving appearance free. WorldRuler separates prescribed state from perceptual feedback, and CineAct checks target frames; verification throughout generated motion remains an additional requirement~\citep{zhai2026worldruler,lin2026cineact}. Selective correction should be tested under fixed execution traces before allowing visual feedback to modify rule-bearing state. Different update policies are needed for authoritative variables, inferred geometry, and cached appearance.

Reward-aligned robotic world models offer candidate training signals for this boundary. RoboAlign-R1 distills a multimodal judge into a reward model for post-training, while RoboImagine combines semantic preferences over candidate futures with visual-consistency feedback~\citep{wu2026roboalign,wu2026roboimagine}. Applying such feedback to CWM renderers is a research direction: executor-derived event checks could accompany perceptual and task-level rewards, with ablations testing whether improved judged quality also preserves the prescribed transitions.

Evaluation can combine inexpensive replay of audited branches with closed-loop episodes where actions depend on generated observations. The latter reveals whether visual errors change later decisions or contaminate persistent state. Reporting task success, failure stage, correction cost, and action-to-visible-consequence latency together would show whether richer executable control improves an interactive system, rather than just a selected clip.

\section{Conclusion}
\label{sec:conclusion}

Code world models allocate selected world decisions to executable representations and visual realization to learned generators. Six code responsibilities explain their capabilities more directly than a list of backbones or release dates. Rules, simulation, proxies, verification, memory, and authoring provide different forms of control, with distinct costs and failure modes. Their value depends on the task: physical simulation can be essential for a modeled interaction, unnecessary for a logical rule, or overly restrictive for unresolved motion. Comparing systems therefore requires independent treatment of code responsibility, interface information, and operating horizon, together with evaluation of program correctness and faithful visual realization. Reliable delegation across this boundary is the central challenge for controllable and reusable visual worlds.

\section*{Limitations}
\label{sec:limitations}

This review is a representative synthesis of public reports and project releases in the stated literature snapshot, supplemented by targeted source checks. We do not independently rerun the systems. Code roles overlap within methods, and primary-role groupings are explanatory choices rather than mutually exclusive classes. Persistent-runtime support is distinguished from evidence of reliable, real-time closed-loop behavior. Differences in conditions, hardware, task coverage, and evaluators prevent a common empirical ranking. The PairedStateBench values retain their original aggregation and uncertainty limitations. Coda-DaVinci's descriptive comparisons motivate task-dependent analysis but do not establish an optimal routing policy or universal benefits of simulation. Related-survey comparisons describe the focus of the cited versions, including shared architectural ideas. The selection guidance and evaluation principles in Sections~\ref{sec:task_adaptive}--\ref{sec:future} are a synthesis and research proposals, not new experimental results.

\bibliography{ref}

\end{document}